\documentclass[letterpaper, 10 pt, conference]{ieeeconf}
\IEEEoverridecommandlockouts
\makeatletter
\let\NAT@parse\undefined
\makeatother
\usepackage[numbers]{natbib}
\usepackage[bookmarks=true]{hyperref}
\hypersetup{hidelinks}
\usepackage[dvipsnames]{xcolor}
\usepackage{booktabs}
\usepackage{tabularx}
\usepackage{amsmath,amssymb,amsfonts}
\usepackage{multirow}
\usepackage{bm}
\let\labelindent\relax
\usepackage{enumitem}
\usepackage{stfloats}
\usepackage{textcomp}
\usepackage{float}
\usepackage{graphicx}
\usepackage{needspace}
\usepackage{subcaption}

\newif\ifdraftcomments
\draftcommentstrue

\makeatletter
\long\def\@makecaption#1#2{\ifx\@captype\@IEEEtablestring
  \footnotesize\begin{center}{\normalfont\footnotesize #1}\\
  {\normalfont\footnotesize\scshape #2}\end{center}\@IEEEtablecaptionsepspace
  \else
  \@IEEEfigurecaptionsepspace
  \setbox\@tempboxa\hbox{\normalfont\footnotesize {\bfseries #1.}~~ #2}%
  \ifdim \wd\@tempboxa >\hsize
    \setbox\@tempboxa\hbox{\normalfont\footnotesize {\bfseries #1.}~~ }%
    \parbox[t]{\hsize}{\normalfont\footnotesize \noindent\unhbox\@tempboxa#2}%
  \else
    \hbox to\hsize{\normalfont\footnotesize\hfil\box\@tempboxa\hfil}%
  \fi\fi}
\makeatother

\makeatletter
\let\@oldmaketitle\@maketitle
\renewcommand{\@maketitle}{\@oldmaketitle
  \begin{center}
  \includegraphics[width=0.85\textwidth]{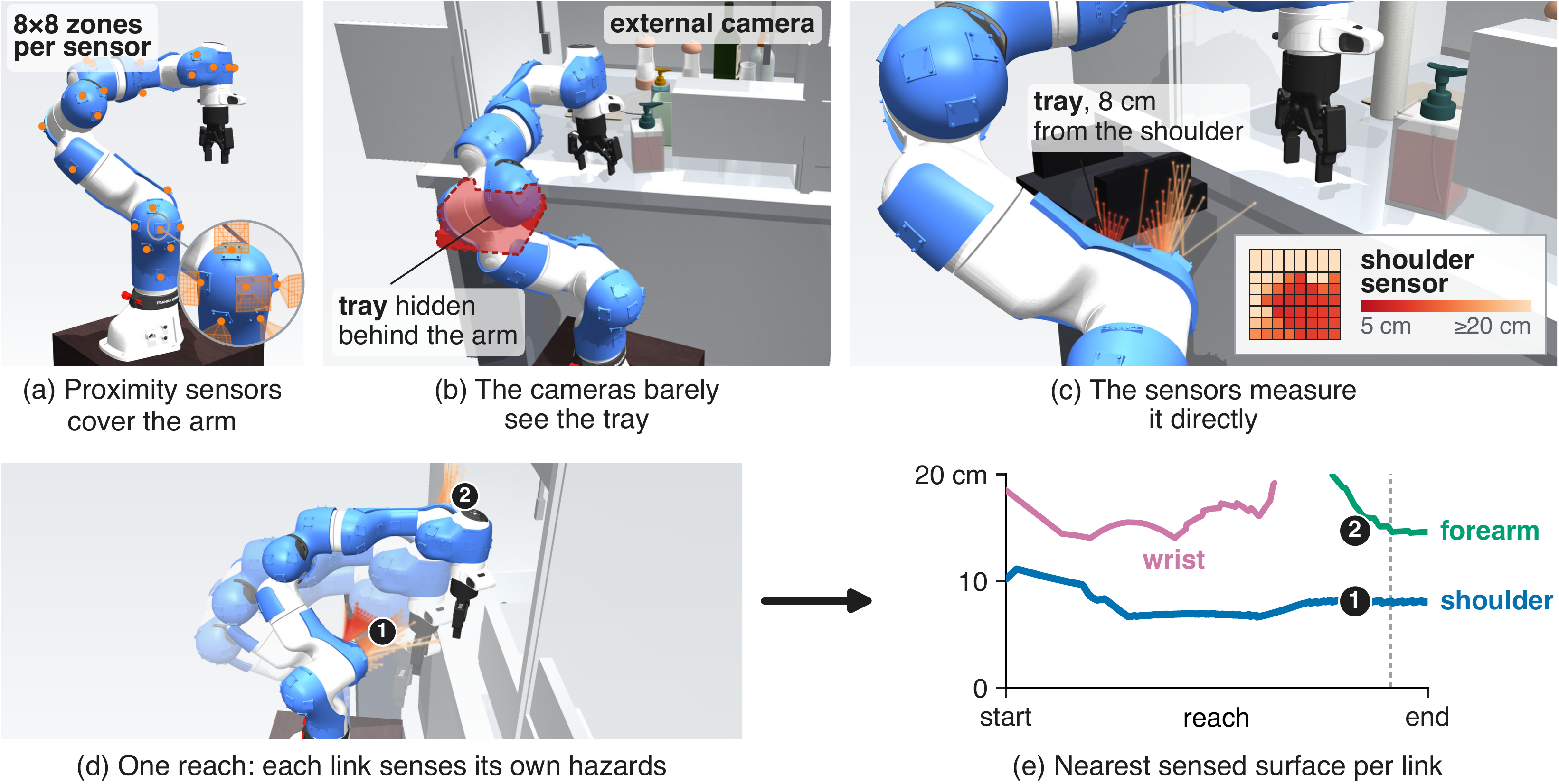}
  \end{center}
  \setcounter{figure}{0}\refstepcounter{figure}\label{fig:teaser}
  \noindent\parbox{\textwidth}{\footnotesize {\bfseries Fig.~\thefigure.}~~\textbf{Sensing beyond the end-effector.} (a)~Proximity sensors cover the arm. (b)~In the camera view, the tray is mostly hidden behind the arm. (c)~The shoulder sensor measures it directly, 8\,cm away. (d)~During reach, each link senses obstacles near it. (e)~Nearest sensed surface per link within 20\,cm.}
  \vspace{10pt}}
\makeatother

\title{\LARGE \bf Sense What You Can't See: Learning Whole-Body Representations for Collision-Aware Manipulation}

\author{Jay Vakil$^{1}$, Amine Boubrit$^{2}$, Artemis Shaw$^{1}$, Ekshan Raj Verma$^{1}$, Sayak Ray$^{1}$, Ava Abderezaei$^{1}$,\\
Anuj Pasricha$^{1}$,
Carson Kohlbrenner$^{1}$, Caleb Escobedo$^{1}$, Nikolaus Correll$^{3}$, and Alessandro Roncone$^{1}$%
\thanks{$^{1}$University of Colorado Boulder, Boulder, CO, USA}%
\thanks{$^{2}$Independent researcher}%
\thanks{$^{3}$University of Notre Dame, Notre Dame, IN, USA}%
\thanks{Correspondence: \texttt{jay.vakil@colorado.edu}}%
}

\begin{document}

\maketitle
\thispagestyle{empty}
\pagestyle{empty}

\begin{abstract}
Robots operating in cluttered and constrained environments must avoid collisions with their whole body, not just the gripper. Current learned manipulation policies rely on cameras to perceive their surroundings. Clutter and robot self-occlusion can obscure nearby obstacles from cameras, making it difficult to infer local geometry relative to the robot's body. Proximity sensors mounted across the robot's body measure nearby surface distances directly. We study when such sensing is needed for learned manipulation, and how much of it is needed. To this end, we introduce \emph{PC-ACT}, a proximity-conditioned policy that adds whole-body proximity sensing to Action Chunking with Transformers (ACT). PC-ACT encodes each sensor's recent measurements with a shared, geometrically pretrained encoder, tags the result with the sensor's location on the robot, and fuses these tokens with camera images and joint states to predict collision-aware actions. Across ten simulated environments with obstacles hidden from the cameras, PC-ACT raises collision-free task success from 42.7\% to 87.5\% and reduces hazardous-contact exposure from 30.9\% to 1.7\%. In separate tasks with visible obstacles, the benefit vanishes, suggesting that proximity sensing primarily fills visual blind spots. Without retraining, the benefit persists across nine simulated time-of-flight sensor configurations at the same body sites and when sensing is restricted to the 16 wrist and forearm sensors, whereas 20 sensors spread evenly over the arm recover little of it. Inference-time interventions show that the policy depends on live proximity measurements and on the body site each one comes from.
\end{abstract}

\section{Introduction}

Robots operating in homes and laboratories must adapt to constrained and cluttered spaces. In such environments, completing a manipulation task requires the robot to move through the space and avoid unintended contact with its surroundings. Current learned manipulation policies~\cite{zhao2023act,chi2024diffusionpolicyvisuomotorpolicy} solve tasks in structured environments by relying on wrist-mounted and external cameras~\cite{bharadhwaj2023roboagent,khazatsky2025droidlargescaleinthewildrobot}. Cameras provide rich scene context, but they may miss obstacles hidden behind clutter, surrounding surfaces, or the robot itself (Fig.~\ref{fig:teaser}b). When collision-relevant obstacles are occluded, scenes that differ only in what lies behind the occlusion yield indistinguishable camera observations while requiring different collision-free actions. Even when obstacles are visible, the policy must infer their proximity to individual robot links, a distance that changes continuously with the robot's configuration. We investigate measuring collision-relevant geometry directly through whole-body proximity sensing to complement vision.

Proximity sensors measure distances to nearby surfaces relative to the robot's body without requiring visibility from cameras~\cite{navarro2021proximity}, providing a complementary sensing modality to vision. Distributing these sensors across the robot's body allows individual links to perceive nearby space that may be inaccessible to cameras (Fig.~\ref{fig:teaser}d,e). Such measurements are particularly useful for safe manipulation and avoiding collisions with nearby objects~\cite{escobedo2021contactanticipationphysicalhumanrobot,borelli2024generatingwholebodyavoidancemotion,caroleo2026quadrupedobstacleavoidancefootstep}.

However, each sensor yields a small, sparse range measurement whose interpretation depends on its location on the robot's body. This presents a challenge when incorporating the sensory measurements into a learned manipulation policy. Furthermore, multimodal policies can learn to ignore a secondary modality when vision explains most of the demonstrations~\cite{liu2025factr}.

To address this challenge, we introduce \emph{PC-ACT}, a proximity-conditioned policy built on Action Chunking with Transformers (ACT)~\cite{zhao2023act}. PC-ACT encodes each sensor's recent readings with a shared encoder, tags the result with the sensor's location on the robot, and combines it with camera images and joint states to predict actions. No collision controller, motion planner, or reflex modifies the predicted actions, so the policy learns the margin of safety that the robot would keep. Prior work combines distributed proximity sensing with imitation-learning for collision-avoidance in humanoid motions ~\cite{kim2024armor}. We instead focus on manipulation in which the cameras cannot resolve the collision-relevant geometry and when proximity is needed to complete such tasks without contact, whether the policy actually uses it, and what sensing it requires.

Using PC-ACT, our experiments address three questions:
\begin{itemize}
\item whether direct body-relative measurement helps beyond visual blind spots, or primarily addresses them;
\item how much sensing a policy needs: how far resolution, frame rate, sensor count, and coverage can be reduced before the benefit diminishes, informing the design of robotic sensor skins;
\item can a trained policy transfer to different sensor hardware without retraining?
\end{itemize}

Across multiple simulated environments with occluded and visible obstacles, PC-ACT improves collision-free task success from $42.7\% \rightarrow 87.5\%$. A policy trained with all $40$ sensors and tested with only task-relevant sensors still achieves $85.9\%$ collision-free task success, while non-task-relevant sensors spread evenly over the arm reach only $52.6\%$. Evaluated without retraining on various simulated time-of-flight sensor configurations at the same body sites, achieves $78.9\%-89.4\%$ collision-free task success. We have also 3D printed the sensor skin and fitted it to a physical Franka FR3 (Fig.~\ref{fig:real}).

In summary, our contributions are:
\begin{itemize}
\item simulated manipulation environments with collision-relevant obstacles that are visible and occluded to the camera, so that scenes that look identical to the cameras require different collision-free actions;
\item PC-ACT, a visuomotor policy that keeps each proximity sensor as a body-anchored token produced by a shared, geometrically pretrained spatiotemporal encoder, so that reliance on individual readings and their body sites can be tested directly;
\item an evaluation showing that whole-body proximity substantially improves collision-free manipulation when obstacles are hidden from the cameras, while in five unmatched visible-obstacle tasks the mean benefit vanishes;
\item inference-time interventions and ablations showing that the policy depends on live proximity measurements and their body-site associations, and that neither a scalar nearest-distance input nor a reactive rule reproduces the benefit;
\item an analysis of sensor coverage and test-time sensor changes in simulation, showing that coverage of collision-relevant regions matters more than sensor count or resolution.
\end{itemize}

\section{Related Work}

\subsection{Visuomotor policies and occlusion}
Learned visuomotor policies such as ACT~\cite{zhao2023act} and Diffusion Policy~\cite{chi2024diffusionpolicyvisuomotorpolicy} map camera images and proprioception to action sequences, and large demonstration datasets have extended them across tasks and scenes~\cite{bharadhwaj2023roboagent,khazatsky2025droidlargescaleinthewildrobot}. These policies inherit the field of view of their cameras: they avoid collisions only insofar as the demonstrations and the images make obstacles inferable. One response is to estimate geometry outside the camera's line of sight~\cite{liu2026egovisionworldmodelhumanoid}; we instead add a sensing modality that measures it.

\subsection{Proximity sensing for robot manipulation}
Proximity sensors fill the gap between distant cameras and contact sensing: mounted on the robot, each sensor measures the space around its own part of the body, including regions the cameras cannot see~\cite{soukhovei2026form,navarro2021proximity}.

Proximity sensing has long been used for whole-arm collision avoidance with hand-designed reactive controllers~\cite{CHEUNG19929,lam2012collision}, including proximity servoing for redundant arms~\cite{ding2020collision}, full-surface sensing~\cite{fan2021aurasenserobotcollisionavoidance}, and multi-zone time-of-flight (ToF) sensing~\cite{borelli2024generatingwholebodyavoidancemotion}. More recently, proximity sensing has been incorporated into learned policies. ARMOR equips a humanoid robot with distributed ToF sensors and trains a transformer policy on motion-planner demonstrations to produce collision-avoiding arm motion~\cite{kim2024armor}. TACT conditions ACT on whole-body skin readings that include both proximity and contact~\cite{murooka2025tact}. Proximity and touch have also been used to learn tool use~\cite{aoyama2025few}. Unlike depth cameras, which still miss surfaces occluded from their viewpoint, body-mounted sensors observe the space next to each link.

PC-ACT shares ARMOR's general recipe of distributed ToF sensing and transformer-based imitation, and we do not claim that combination as novel. Our work differs in what it asks. First, we study manipulation: the policy must grasp, place, or push objects, proximity must be fused with vision to do so, and success requires both task completion and no hazardous contact. Second, we target geometric observability: we construct scenes in which the collision-relevant geometry cannot be recovered from the cameras, contrast them with visible obstacles, and test whether the policy relies on each reading and its body site. Third, we characterize sensing requirements: how the benefit depends on coverage, resolution, frame rate, and sensor model, which informs the design of sensor skins.

\subsection{Multimodal sensing for manipulation}

Touch and force sensing capture physical interactions that vision misses, and have been used to learn fine grasps~\cite{mao2024learningfinepinchgraspskills} and contact-rich skills~\cite{yang2023seq2seq}; Lee et al.~\cite{lee2019makingsensevisiontouch} learn self-supervised representations that fuse vision, haptics, and proprioception. Providing such information does not ensure that a policy uses it: FACTR~\cite{liu2025factr} finds that vision-force policies over-rely on vision and counters this with a visual-corruption curriculum. Proximity differs in that it senses surfaces before contact, and the meaning of each reading depends on where its sensor sits on the robot. We therefore test not only whether proximity improves collision-aware manipulation, but whether the policy relies on the measurements and their sensor-site associations.

\section{Problem Formulation and Method}\label{sec:method}

\subsection{Problem formulation}

We consider manipulation in cluttered and constrained environments where success requires completing a task without unintended contact anywhere on the robot's body. A scene $s$ fixes the task and the configuration of all obstacles, and a policy $\pi$ maps observations $o_t$ to actions. Our objective is collision-free success,
\begin{equation}
S_{\mathrm{CF}}(\pi)=\Pr_{\tau\sim p_\pi}\!\left[\text{task completed and no hazardous contact}\right],
\label{eq:objective}
\end{equation}
where $p_\pi$ denotes the distribution of rollouts across scenes under policy $\pi$, and intended contact with the manipulated object is excluded. We learn $\pi$ by imitation from an expert with access to obstacles the policy's cameras may miss: a scripted planner with access to the full scene geometry.

\textbf{Why cameras alone can fail.} A camera-based observation $o^{\mathrm{v}}_t=(I_t,q_t)$ need not determine the collision-relevant obstacles. Under occlusion, two scenes can produce the same observation, $o^{\mathrm{v}}_t(s_1)=o^{\mathrm{v}}_t(s_2)$, while the expert chooses different actions, $a_t^*(s_1)\neq a_t^*(s_2)$. A vision-only policy cannot condition on this hidden difference. If no common action permits collision-free completion and the available observation history does not resolve the ambiguity before the decision, the policy cannot guarantee success in both scenes. Even when an obstacle is visible, the clearance between each link and the obstacle must be inferred from pixels.

\begin{figure*}[!t]
\centering
\includegraphics[width=0.88\textwidth]{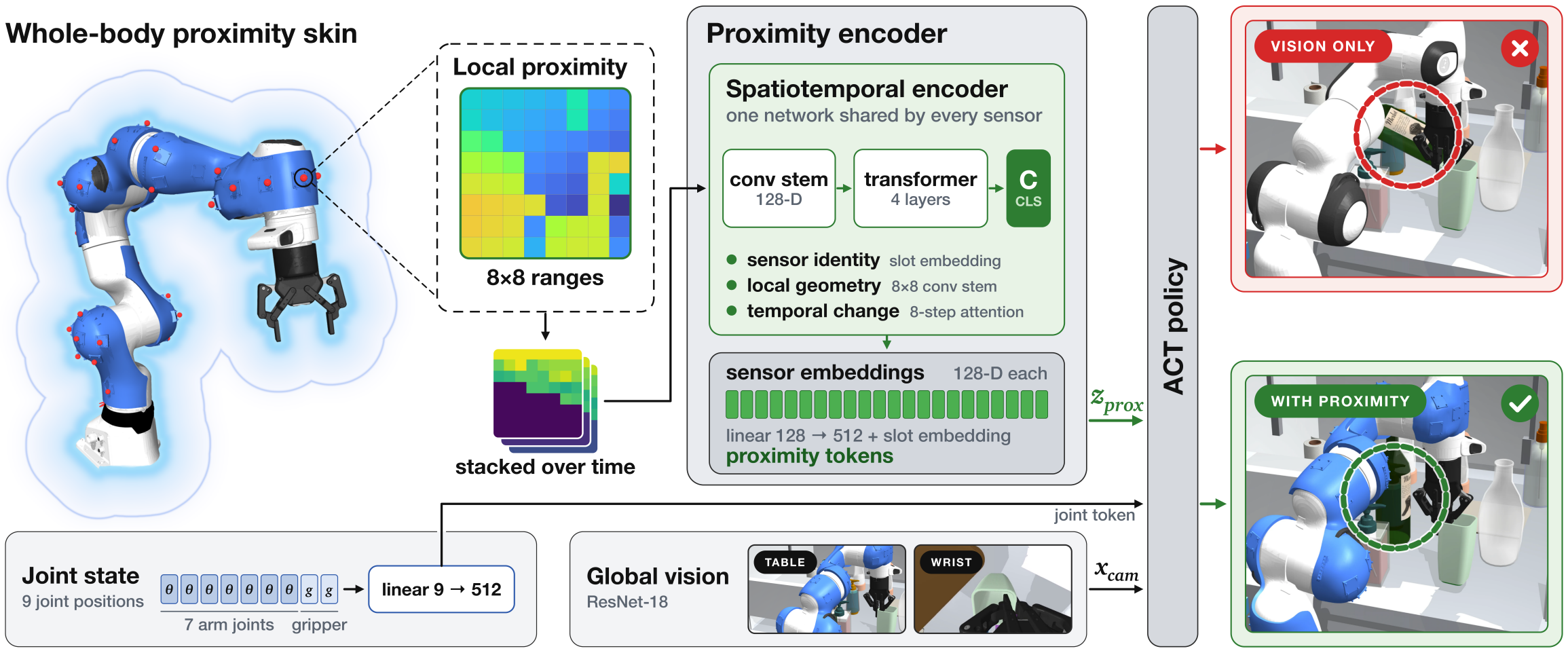}
\caption{\textbf{PC-ACT architecture.} A shared CNN and temporal transformer map each sensor's 8-frame history of $8\times8$ ranges to a 128-D token. Each token is tagged with a learned embedding for its sensor location and combined with camera and proprioceptive features in ACT.}
\label{fig:architecture}
\end{figure*}

\textbf{Our approach.} We augment the policy's observations with body-mounted proximity measurements. Proximity sensors distributed over the arm measure nearby surfaces relative to individual links, giving $o_t=(I_t,q_t,\bar P_{t-L+1:t})$, where $\bar P_{t-L+1:t}$ denotes the processed proximity history over the last $L$ control steps. These readings can distinguish the two scenes above whenever $\bar P_{t-L+1:t}(s_1)\neq \bar P_{t-L+1:t}(s_2)$. Using these measurements requires two things: turning each sensor's local range field into features useful for action, and interpreting each reading by where on the body it comes from, without hard-coding one sensor setup. PC-ACT addresses the first with a shared spatiotemporal encoder (Sec.~\ref{sec:encoder}) and the second with a separate learned embedding for each sensor's location (Sec.~\ref{sec:pcact}). At time $t$, PC-ACT predicts a $K$-step action chunk,
\begin{equation}
\hat A_{t:t+K-1}=\pi_\theta(I_t,q_t,\bar P_{t-L+1:t}),
\label{eq:policy}
\end{equation}
while ACT omits the proximity input. Each action specifies seven absolute joint-position targets and a gripper command; collision avoidance is learned from demonstrations, with no separate collision controller in the learned policy. The architecture is shown in Fig.~\ref{fig:architecture}.

\subsection{Distributed whole-body proximity sensing}\label{sec:sensing}

We procedurally generate an artificial sensor skin using GenTact~\cite{Kohlbrenner_2025}, placing $N=40$ multizone time-of-flight (ToF) sensors on links 1--6 of a Franka FR3 with a Robotiq 2F-85 gripper (none on link 7 or the gripper). We model the sensor setup in MuJoCo~\cite{todorov2012mujoco} and 3D print the skin to fit the physical robot (Fig.~\ref{fig:real}). Each simulated sensor returns an $8\times8$ range grid over a $45^\circ$ field of view,
\begin{equation}
P_t^{(i)} \in \mathbb{R}^{8\times8},
\qquad
P_t =
\left[
P_t^{(1)},\ldots,P_t^{(N)}
\right]
\in \mathbb{R}^{N\times8\times8}.
\end{equation}
Because each sensor is attached at a fixed position relative to its link, its measurements are naturally associated with a specific region of the body, and we preserve these sensor channels throughout the policy rather than pooling the array.

During data collection, four samples per 66\,ms control step are min-pooled per zone,
\begin{equation}
\bar{P}_t^{(i)}(u,v)=\min_{k\in\{1,\ldots,4\}} P_{t,k}^{(i)}(u,v),
\end{equation}
so that brief close-range returns are retained rather than averaged away; at test time, one sample is taken per step. Ranges between 5\,mm and 20\,cm are mapped to a closeness value, while readings outside this window are set to zero. The proximity stream is rendered independently of the RGB cameras. The simulated sensors ignore returns from the robot's own body and add no hardware noise; we use this as a controlled geometric sensing abstraction and do not model reflectance-dependent dropout, cross-talk, or calibration drift.

\subsection{Shared spatiotemporal encoder}\label{sec:encoder}

A single encoder $E_\phi$, shared across sensors, processes each sensor's history independently. A CNN encodes each $8\times8$ closeness grid into a frame feature, and a four-layer temporal transformer aggregates the last $L=8$ frames into a 128-D representation through a learned CLS token:
\begin{equation}
    z^{\mathrm{prox}}_{t,i}
    = E_{\phi}\left(\bar{P}^{(i)}_{t-L+1:t}\right)
    \in \mathbb{R}^{128}.
    \label{eq:encode}
\end{equation}
The range grid captures local surface geometry that a single nearest distance discards, and the history captures how proximity changes over time. Because $E_\phi$ is shared, it learns one representation of local geometry independent of sensor location; which part of the body a reading comes from is introduced only in the policy (Sec.~\ref{sec:pcact}).

\subsection{Geometric pretraining}\label{sec:pretrain}

We pretrain the encoder on proximity streams collected in an environment separate from the ten evaluation rooms (a fume-hood pick-and-place task; Appendix~\ref{app:environments}), using only the proximity stream: no images or semantic labels. Given a sensor's history, the encoder is trained to predict (i) whether a valid near-field surface is present, (ii) the nearest surface point in sensor-local 3D coordinates, (iii) the current range grid, and (iv) the next range grid:
\begin{equation}
\mathcal L_{\mathrm{pre}}=\mathcal L_{\mathrm{valid}}+5\mathcal L_{\mathrm{xyz}}+\mathcal L_{\mathrm{recon}}+0.5\mathcal L_{\mathrm{future}}.
\label{eq:pre}
\end{equation}
These objectives encourage the representation to retain both local surface structure and its short-term evolution. We then discard the prediction heads and fine-tune the encoder jointly with the policy, so pretraining provides an initialization rather than a fixed feature extractor.

\subsection{Proximity-conditioned ACT}\label{sec:pcact}

Each 128-D token is projected to ACT's 512-D width by a projection shared across sensors,
\begin{equation}
p_{t,i}=W_{\mathrm{prox}}\,z^{\mathrm{prox}}_{t,i}+b_{\mathrm{prox}}\in\mathbb{R}^{512},
\end{equation}
and a learned embedding for each sensor site enters the transformer as a positional encoding, allowing the policy to distinguish where on the robot a reading originated. The transformer memory is
\begin{equation}
M_t=\left[\,z_t,\; e^q_t,\; p_{t,1},\ldots,p_{t,N},\; V_t\,\right],
\end{equation}
where $z_t$ is the ACT conditional-VAE latent, $e^q_t$ the robot-state token, and $V_t$ the ResNet-18 image features from the external and wrist cameras (Fig.~\ref{fig:architecture}). Training uses the ACT objective, $\mathcal L_{\mathrm{policy}}=\mathcal L_{\ell_1}+10\mathcal L_{\mathrm{KL}}$, and gradients propagate through both ACT and the proximity encoder. Because proximity reaches the actions only through these tokens, interventions on the tokens (Sec.~\ref{sec:design_controls}) test the representation directly. Because the encoder is shared and sensor location is encoded separately, the design allows the same trained policy to be evaluated with different sensor models at the same sites without retraining.

\section{Experimental Design}

\subsection{Tasks}\label{sec:design_visibility}

\begin{figure*}[t]
\centering
\includegraphics[width=0.46\textwidth]{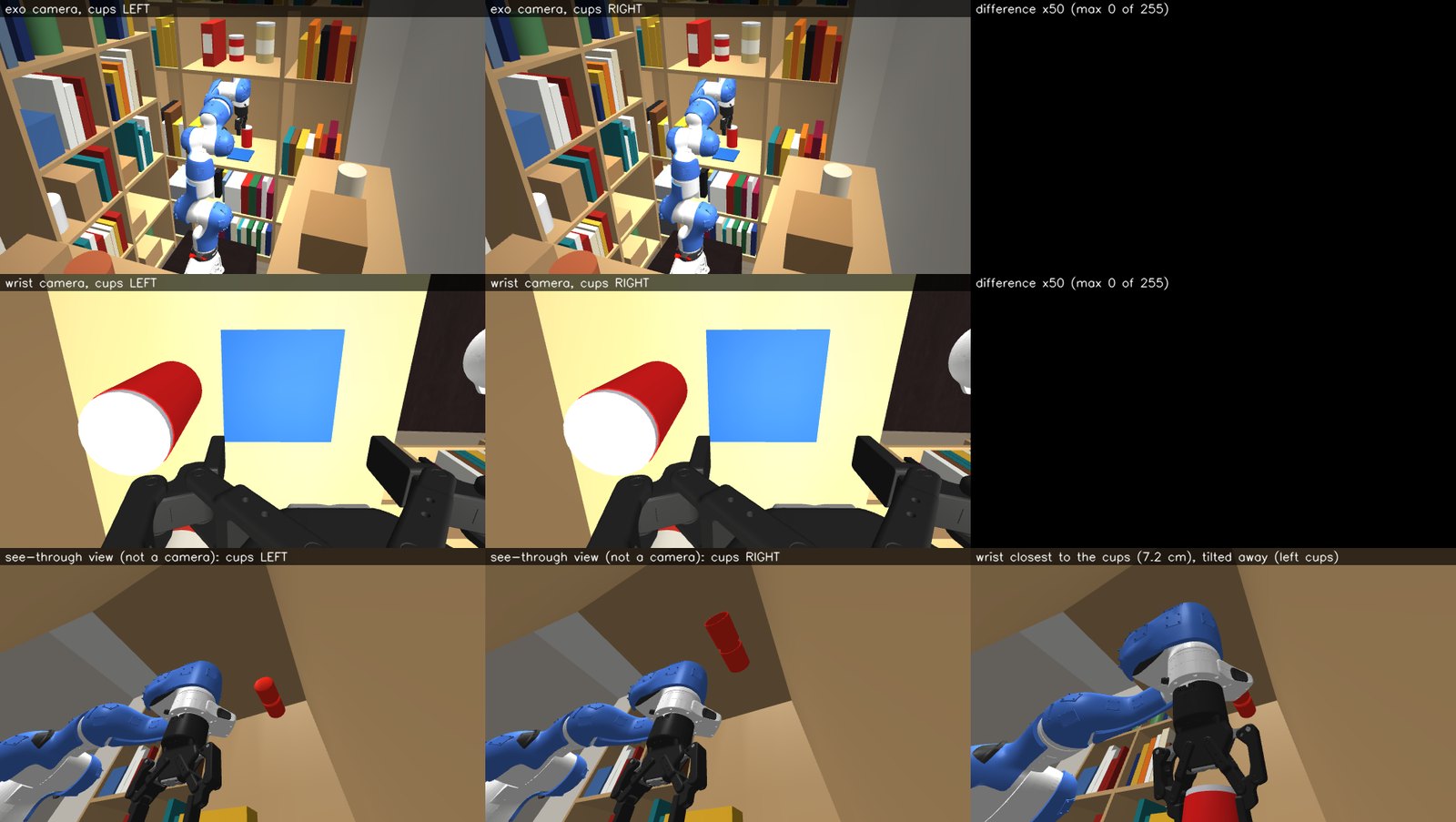}\hfill
\includegraphics[width=0.46\textwidth]{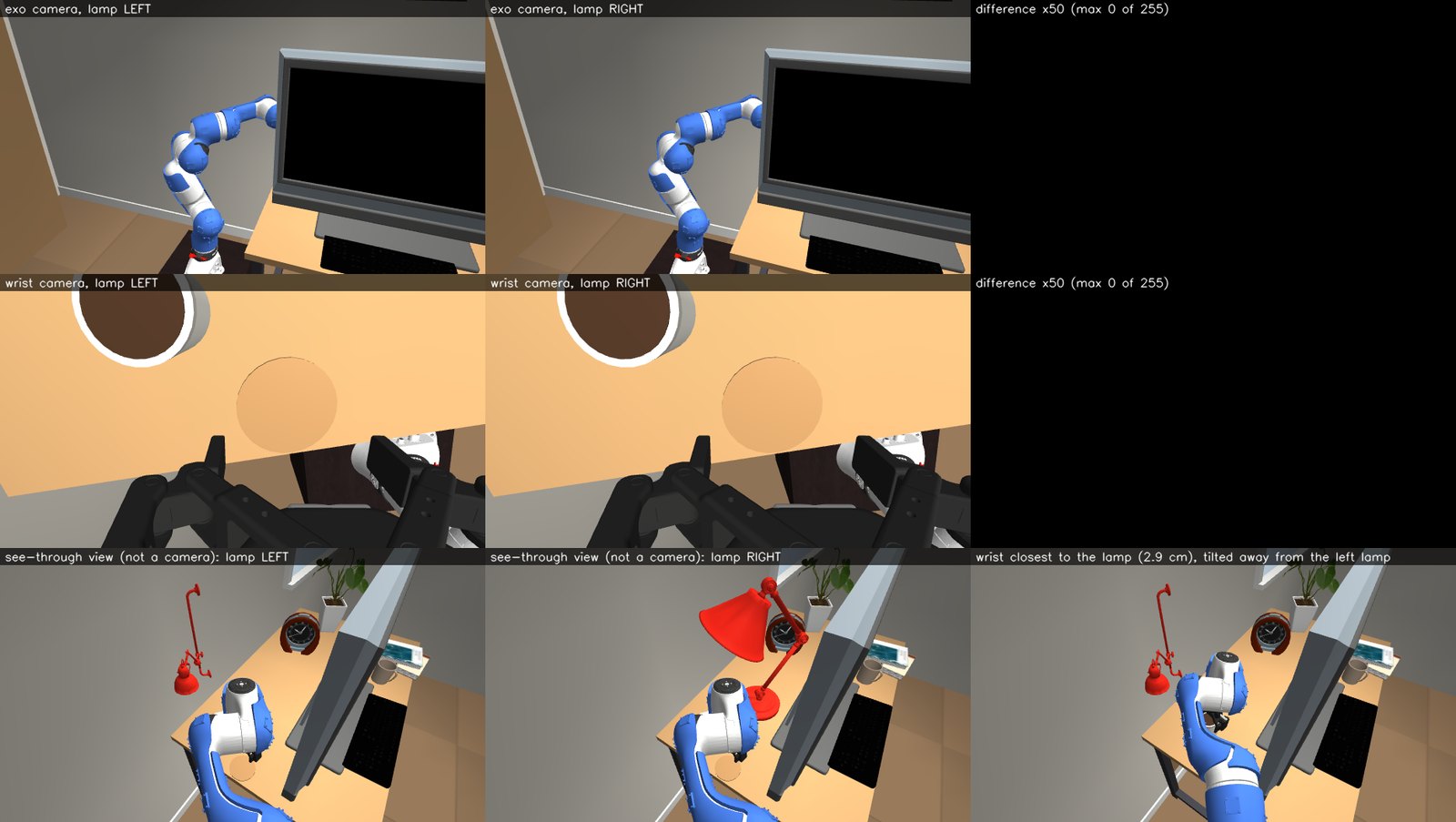}
\caption{\textbf{The obstacle is invisible to both cameras} (two representative rooms). Left: hanging-cups pantry; right: home-office desk. Top two rows: external and wrist camera images with the hidden obstacle in its two configurations, and their pixel difference (amplified $\times50$; identical images appear black). Bottom row: a see-through render, not available to the policy, showing where the obstacle is.}
\label{fig:app_hidden_check}
\end{figure*}

\textbf{Environments} We construct simulated rooms that resemble real-world settings with varying obstacle placements. Obstacles are placed near the sensed parts of the arm and are designed when the robot must decide how to move (Fig.~\ref{fig:app_hidden_check}). In some of the environments, moving the occluded obstacle to the other side leaves the camera images and robot pose unchanged, while the proximity readings change. A scripted expert with priviledged access to the scene geometry and simulator knowledge collects data. The expert pauses briefly before its avoidance motion so that the policy's next action query observes the obstacle. The main environments represented a shelf, labratory bench, under-the-sink cabinet, kitchen counter, a shelf with hanging cup , a refrigerator with a wine rack, a kitchen cabinet with stored pans, and home-office desk with lamps (Table~\ref{tab:rooms}, Appendix~\ref{app:data-collection}). 

\textbf{Visible-obstacle tasks.} We also test environments where obstacles are in direct view of the camera, the tasks include: fume-hood pushing, shelf pick-and-place, shelf pushing, kitchen pick-and-place, and kitchen pushing.

\subsection{Policies and training}

We train a separate policy for each room and method. ACT\cite{zhao2023act} and PC-ACT use the same demonstrations, train--validation split, action representation, and training recipe (Appendix~\ref{app:hyperparameters}), and differ only in whether proximity tokens are present. Both execute a 50-step action chunk open loop and use the best-validation checkpoint. A camera-only Diffusion Policy~\cite{chi2024diffusionpolicyvisuomotorpolicy}, trained with its own recipe (1000 epochs, batch size 32, learning rate $10^{-4}$), serves as a second camera-only baseline. Every policy is evaluated on the same 100 matched scenes per room.

\textbf{Metrics.} We report \emph{collision-free placement} ($S_{\mathrm{CF}}$), task success, collision-free rollouts, which contain no hazardous contact regardless of task outcome, and \emph{exposure}, the fraction of audited 2\,ms physics frames with contact against the hidden obstacle, other scene geometry, or clutter, pooled per room and averaged over rooms. Placement measures task completion, collision-free placement the joint objective in Eq.~\eqref{eq:objective}, and exposure the extent of contact rather than its occurrence. We summarize the effect of proximity by the proximity benefit
\begin{equation}
\Delta_{\mathrm{CF}}=S^{\text{PC-ACT}}_{\mathrm{CF}}-S^{\text{ACT}}_{\mathrm{CF}},
\label{eq:delta}
\end{equation}
the difference in collision-free placement between PC-ACT and ACT trained on the same demonstrations.

\subsection{Changing the sensors}\label{sec:design_sensors}

With the trained policy and encoder fixed, we change the sensors at test time in the ten hidden-obstacle rooms, measuring performance relative to camera-only ACT and to full-sensor PC-ACT. \emph{Sensor models}: we replace the training sensor, an idealized depth sensor with VL53L5CX-like optics ($45^\circ$, $8\times8$ zones, 60\,Hz, no range limits), at the same 40 sites with nine simulated ToF configurations that differ in zone count, frame rate, field of view, and range (Appendix~\ref{app:profiles}). \emph{Coverage and failures}: we retain only the 16 wrist and forearm sensors, keep 10 or 20 sensors spread evenly over all links, disable 10--75\% of the sensors at random in each episode, or add zero-mean Gaussian depth noise ($\sigma=1$ or 2\,cm) (Appendix~\ref{app:profiles}). Because learned location embeddings are tied to one layout, these tests change the sensor hardware and coverage but not the sensor layout.

\subsection{Does the policy use proximity?}\label{sec:design_controls}

A policy given an extra input may improve without using it, for example through added capacity. We therefore alter the proximity input of a trained PC-ACT at inference time, with the weights and the visual and proprioceptive processing unchanged. \emph{Proximity off} makes every sensor report no return, so every closeness grid is empty, as if no surface were within 20\,cm of the arm. \emph{Zeroing} replaces every sensor token with zeros after the encoder, removing the content while keeping the token slots. \emph{Substitution} uses readings recorded in another scene, which are real, in-distribution readings at the correct body sites but do not correspond to the current scene. \emph{Within-link} and \emph{across-link shuffling} move every sensor's reading to a different sensor slot on the same link or on any link, with the mapping fixed for the whole episode, so the policy receives the current scene's readings at the wrong places on its body.

Two baselines test simpler uses of proximity. A separately trained \emph{nearest-distance} baseline replaces each sensor's $8\times8$ grid with its single nearest distance, testing the benefit of structured range fields. A hand-designed \emph{reactive rule} added to ACT slows down or backs off when proximity readings indicate a nearby surface, testing whether simple reactive avoidance achieves comparable results.

\section{Results}\label{sec:results}

\subsection{Hidden obstacles}

\begin{table}[!t]
\centering
\caption{Ten hidden-obstacle rooms: mean across rooms (\%), 100 matched scenes per room. CF is collision-free; exposure is the fraction of audited 2\,ms physics frames in hazardous contact.}
\label{tab:main}
\setlength{\tabcolsep}{2.8pt}
\begin{tabular}{lrrrr}
\toprule
Policy & Place & CF place & CF run & Exposure \\
\midrule
ACT & 52.9 & 42.7 & 46.8 & 30.89 \\
Diffusion Policy & 57.6 & 48.2 & 49.5 & 27.30 \\
PC-ACT & \textbf{91.6} & \textbf{87.5} & \textbf{91.8} & \textbf{1.74} \\
\bottomrule
\end{tabular}
\end{table}

Table~\ref{tab:main} reports mean results across ten hidden-obstacle rooms. PC-ACT raises collision-free placement from 42.7\% to 87.5\% and task placement from 52.9\% to 91.6\%, indicating that improved collision avoidance does not come at the expense of task completion. Hazardous-contact exposure drops from 30.89\% to 1.74\%, a factor of about 18. PC-ACT achieves higher collision-free placement than ACT in all ten rooms, by 13 to 59 points (Table~\ref{tab:rooms}). Camera-only Diffusion Policy reaches 48.2\% collision-free placement, suggesting that the performance gap is not specific to ACT. The performance of both camera-only policies is consistent with the observability limitation in Section~\ref{sec:method}: both complete only about half of their rollouts without hazardous contact (46.8\% and 49.5\%). On the shelf task, ACT completes 47/100 trials and hits the hidden basket in 53; PC-ACT completes 96/100 with no basket contact.

The gain is smallest in the kitchen room (47\% to 60\% collision-free placement), where the radio is present in only half of the episodes and at a random position.

\subsection{Hidden vs.\ visible obstacles}

\begin{table}[!t]
\centering
\caption{Visible-obstacle tasks: collision-free placement (\%), 50 scenes per task. These tasks are not matched to the hidden-obstacle rooms.}
\label{tab:visible}
\begin{tabular}{lrr}
\toprule
Task & ACT & PC-ACT \\
\midrule
Fume-hood pushing & 66 & 74 \\
Shelf pick-and-place & 46 & 52 \\
Shelf pushing & 78 & 66 \\
Kitchen pick-and-place & 98 & 96 \\
Kitchen pushing & 100 & 100 \\
\midrule
Mean & 77.6 & 77.6 \\
\bottomrule
\end{tabular}
\end{table}

In the hidden-obstacle rooms, proximity raises collision-free placement by $\Delta_{\mathrm{CF}}=44.8$ points. In the five visible-obstacle tasks (Table~\ref{tab:visible}), ACT and PC-ACT achieve the same mean collision-free placement of 77.6\%, so $\Delta_{\mathrm{CF}}=0.0$. Individual tasks differ. On shelf pick-and-place, collision-free placement rises from 46\% to 52\%, while collision-free rollouts rise from 52\% to 78\%. On shelf pushing, PC-ACT completes fewer tasks but makes less contact, with exposure falling from 6.4\% to 4.1\%. In fume-hood pushing, neither policy makes hazardous contact, so the difference there reflects task completion rather than avoidance. Most remaining contacts occur at the gripper or other unsensed regions. The contrast is consistent with proximity primarily filling visual blind spots. Because the two sets of tasks differ in geometry, motion, and sensing coverage, however, these results cannot separate visibility from sensing coverage; Section~\ref{sec:proposed} describes a matched comparison that will.

\subsection{Changing the sensors}

\begin{figure*}[!t]
  \centering
  \begin{subfigure}[t]{0.49\textwidth}
    \centering
    \includegraphics[width=\linewidth]{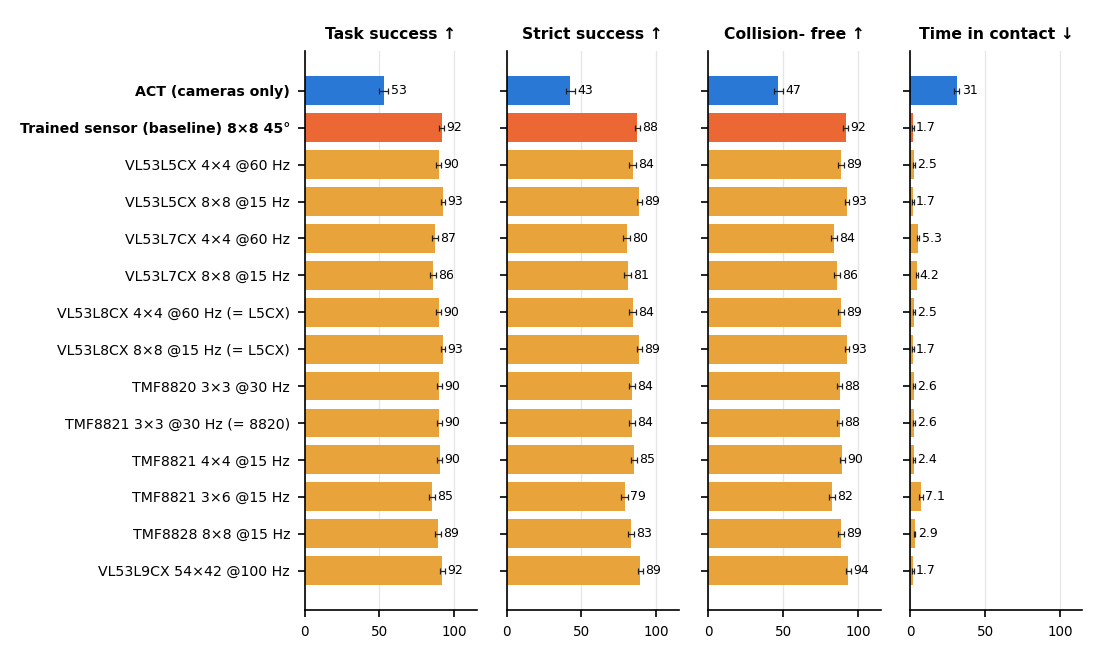}
    \caption{\textbf{Other ToF sensors at test time} (same PC-ACT, no retraining; mean over ten rooms, \%). The VL53L8CX modes are identical in simulation to the corresponding VL53L5CX modes, and the TMF8821 $3\times3$ mode to the TMF8820, so these rows repeat the same runs. Every configuration stays well above camera-only ACT.}
    \label{fig:profiles}
  \end{subfigure}
  \hfill
  \begin{subfigure}[t]{0.49\textwidth}
    \centering
    \includegraphics[width=\linewidth]{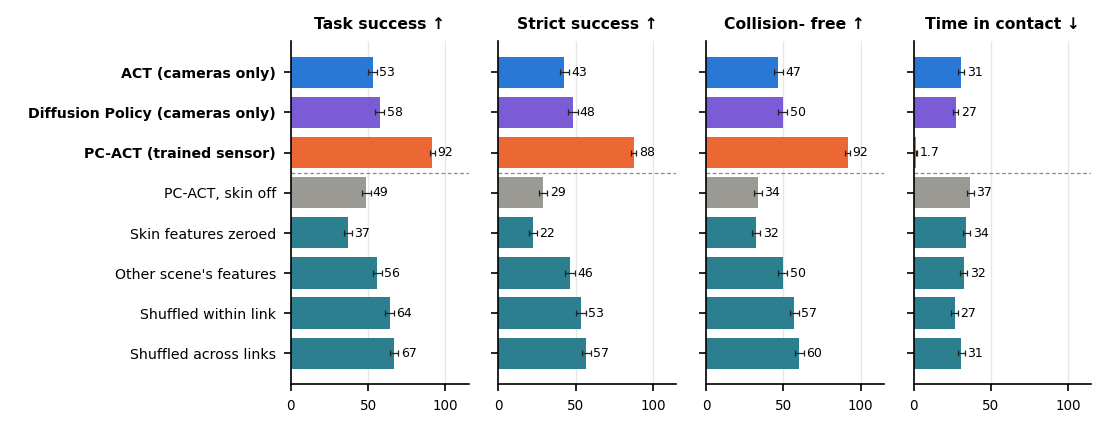}
    \caption{\textbf{Inference-time interventions} across ten rooms: proximity off (every sensor reports no return), sensor tokens zeroed, readings substituted from another scene, and readings shuffled within or across links.}
    \label{fig:interventions}
  \end{subfigure}
  \caption{\textbf{Sensor generalization and inference-time interventions.} Task success is placement, strict success is collision-free placement ($S_{\mathrm{CF}}$), collision-free is collision-free rollouts, and time in contact is exposure (Table~\ref{tab:main}). Error bars: 95\% confidence interval of the room mean (stratified bootstrap over scenes).}
  \label{fig:profiles_and_interventions}
\end{figure*}

\textbf{Sensor models.} Fig.~\ref{fig:profiles} evaluates the same policy on nine distinct simulated ToF configurations from six sensor models, varying zone count from $3\times3$ to $54\times42$ and frame rate from 15 to 100\,Hz. Collision-free placement stays between 78.9\% and 89.4\% for every configuration, against 42.7\% for ACT, and exposure stays at or below 7.1\%, against 30.9\% for ACT. Lowering the frame rate to 15\,Hz at the training resolution leaves performance unchanged, as expected: at evaluation the policy reads one sample per 66\,ms control step, and no tested rate falls below that 15\,Hz control rate. Even $3\times3$-zone sensors retain 84\%. The lowest results come from the VL53L7CX (80--81\%) and the $3\times6$ TMF8821 (79\%, 7.1\% exposure).

\textbf{Coverage.} Retaining only the 16 wrist and forearm sensors at test time yields 85.9\% collision-free placement, compared with 87.5\% using all sensors and 42.7\% for ACT. Spreading 20 sensors evenly over all six links yields only 52.6\%, and 10 such sensors 46.1\% (Table~\ref{tab:sensor_results}). Disabling sensors at random degrades performance gradually: collision-free placement falls to 86.2\%, 79.1\%, 64.3\%, and 52.1\% with 10, 25, 50, and 75\% of the sensors disabled, while exposure rises from 3.2\% to 31.8\%. Twenty randomly chosen sensors (64.3\%) outperform twenty evenly spread ones (52.6\%), which suggests that what matters is whether the sensors facing the hazard are kept, not how many remain or how evenly they cover the arm.

\textbf{Measurement noise.} Adding zero-mean Gaussian depth noise with standard deviations of 1 and 2\,cm yields collision-free placement of 87.2\% and 88.4\%, respectively, compared to 87.5\% without noise. The policy is robust to these levels of simulated measurement noise.

\subsection{Does the policy use proximity?}

\textbf{Interventions.} Switching proximity off at test time reduces shelf completion from 96/100 to 48/100, close to ACT's 47/100. Across all ten rooms, collision-free placement drops from 87.5\% to 29.0\%, below ACT's 42.7\%. Because proximity off presents the reading the policy saw in training whenever nothing was nearby, the policy acts as if the space around the arm were free and commits to motions that hit the hidden obstacle, whereas ACT never learned to rely on such a signal. Zeroing sensor tokens reduces collision-free placement to 22.2\%, and substituting another scene's readings reduces it to 46.4\% (Fig.~\ref{fig:interventions}), so the policy relies on readings from the current scene rather than on in-distribution readings in general. Shuffling readings within or across links reduces it to 53.3\% and 57.0\%, respectively: each reading is preserved but attributed to the wrong place on the arm, and the policy loses 30--34 points. Within-link shuffling is not milder than across-link shuffling; sensors on the same link face different directions, so a within-link swap can move a reading to the opposite side of the arm, which in two-sided rooms indicates the wrong side for the obstacle. These results demonstrate dependence on proximity inputs and sensitivity to sensor assignments, although the interventions also shift inputs away from the training distribution, so they establish dependence rather than isolate the mechanism.

\textbf{Simpler uses of proximity.} Across six rooms, PC-ACT achieves 82.5\% collision-free placement versus 56.3\% for the nearest-distance baseline, although the latter matches or outperforms PC-ACT in the laboratory and under-sink rooms. Adding a reactive slow-down or back-off rule to ACT yields 43.2\% collision-free placement versus 42.7\% for ACT alone, while reducing exposure only from 30.89\% to 25.78\%. The tested reactive rule therefore does not reproduce the benefit.

\section{Discussion}\label{sec:discussion}

\textbf{Proximity resolves what the cameras cannot.} The largest gains occur where the camera-only policies face the ambiguity of Section~\ref{sec:method}: in the hidden-obstacle rooms, both camera-only policies avoid hazardous contact in only about half of the rollouts, while PC-ACT avoids it in 91.8\%. In the visible-obstacle tasks, the mean benefit vanishes and the remaining contacts occur mostly at the gripper or other unsensed regions. Together with the coverage results, this suggests two potential determinants of sensing utility: ambiguity in camera observations and proximity coverage of the collision-relevant geometry.

\textbf{Beyond reactive avoidance.} The reactive rule barely changes ACT's collision-free placement (43.2\% vs.\ 42.7\%). In the hidden-obstacle rooms, avoiding the obstacle requires choosing a different motion depending on which side the obstacle is on, which slowing down or backing off cannot provide. PC-ACT learns this choice from demonstrations: proximity changes which motion the policy selects, not only how fast it moves.

\textbf{Body-site association matters.} Shuffled readings cost 30--34 points even though every measurement is preserved. A reading is useful only together with the knowledge of which link it constrains and where on that link it faces. The shared encoder and separate site embeddings are designed so that the same trained policy can accept other sensor models at the same sites; we have not ablated this design against per-sensor encoders.

\textbf{A learned dependence is also a liability.} With proximity off, PC-ACT falls below ACT (29.0\% vs.\ 42.7\%); with a quarter of its sensors dead, its exposure already rises from 1.7\% to 11.2\%, and with three quarters dead it loses most of its benefit. The policy has come to rely on the skin for avoidance, so losing the sensors leaves it worse off than a policy that never had them. For deployment, this argues for training with sensor dropout or a fallback for sensor failure.

\textbf{Implications for sensor skins.} Placement matters more than count: the 16 wrist and forearm sensors retain nearly the full benefit (85.9\%), while 20 sensors spread evenly over all links recover little of it (52.6\%). Because the hidden obstacles in our rooms threaten the wrist and forearm by construction, the lesson is to cover the links where collisions occur, not to favour these particular links. Resolution matters little: $3\times3$-zone sensors retain 84\% collision-free placement. Frame rate could not matter in these tests, because the policy reads one sample per 66\,ms control step at evaluation and every tested rate was at or above that 15\,Hz rate. Within the simulated conditions studied here, a sparse skin of low-resolution sensors covering the collision-relevant links would suffice.

\section{Limitations and Future Work}\label{sec:proposed}

All policy results are in static simulated environments with idealized proximity measurements and room-specific policies; they do not establish physical safety, dynamic-obstacle avoidance, or transfer across embodiments. The scripted expert pauses before its avoidance motion so that the policy's next action query observes the obstacle, which may favor a policy that can sense it. The visible-obstacle tasks are not matched to the hidden-obstacle rooms, and the interventions move inputs off the training distribution.

\textbf{Visibility $\times$ sensing test.} To test directly whether proximity helps beyond visual blind spots, we will vary whether the cameras can see the obstacle and whether proximity sensors detect it before the expert's actions diverge, within the same tasks. For each combination, we will measure $\Delta_{\mathrm{CF}}(v,c)$, where $v$ denotes camera visibility and $c$ denotes proximity detection. A greater benefit for hidden than for visible obstacles, when both are detectable, will indicate that proximity primarily fills visual blind spots; comparable positive benefits will indicate that it complements vision beyond resolving occlusions. The conditions will match the task, obstacle geometry, reference motion, and training budget, and we will verify (i) indistinguishable camera observations across hidden placements; (ii) clearance from other body parts; (iii) interference with an obstacle-agnostic reference trajectory; and (iv) detection before the expert's actions diverge in detected conditions, and its absence in undetected conditions.

\textbf{Sensor types, layouts, and temporal history.} Training the same architecture with different sensor types (single-zone and lower-resolution ToF) and new GenTact layouts will distinguish test-time robustness from architectural generality. Because learned location embeddings are tied to one layout, a variant that conditions on sensor poses instead of learned embeddings will test transfer to unseen layouts without further training. A matched single-frame encoder will test the contribution of temporal history beyond instantaneous spatial geometry.

\begin{figure}[!t]
\centering
\includegraphics[width=0.75\columnwidth]{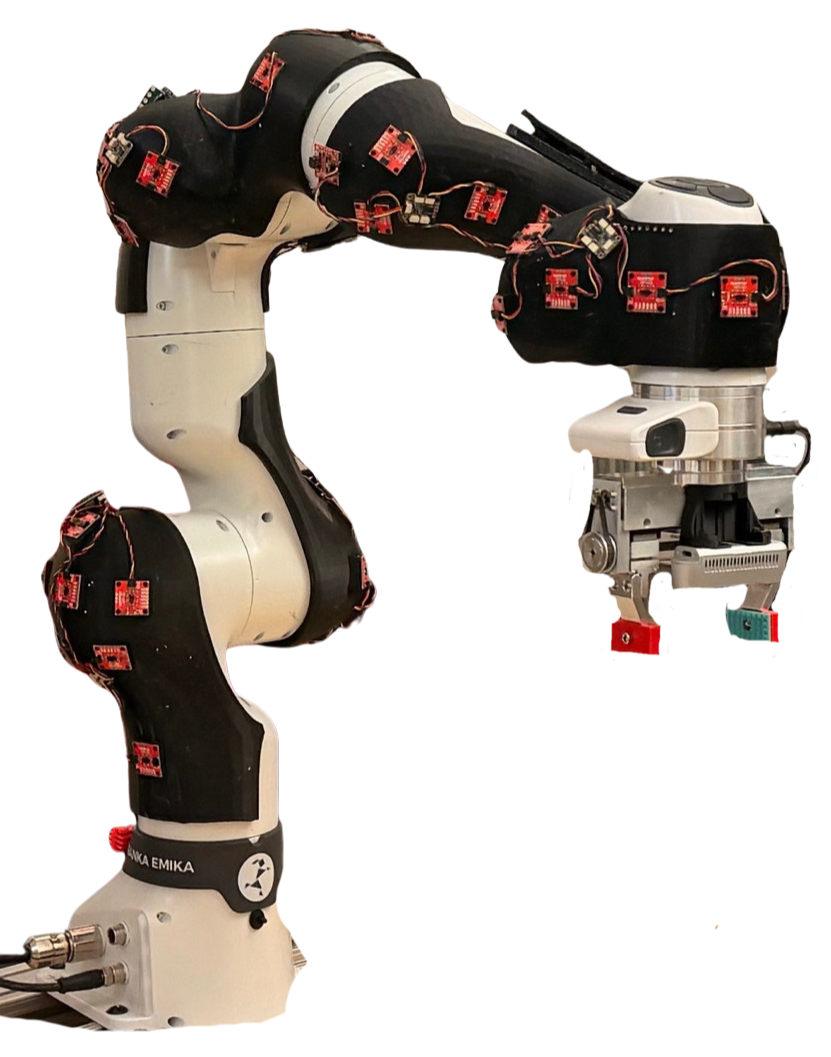}
\caption{\textbf{Physical platform.} A Franka FR3 equipped with a distributed proximity sensor skin.}
\label{fig:real}
\end{figure}

\textbf{Physical pilot.} The robot and sensor skin are built (Fig.~\ref{fig:real}). We plan a controlled bin-placement task on a physical Franka FR3 with two versions: one with an obstacle hidden from the cameras behind the arm, and one with the same obstacle visible. In both, the sensors can detect it. ACT and PC-ACT will train on the same teleoperated demonstrations, in which the operator can see the obstacle, and will be evaluated on paired trials under both conditions. An independent collision safeguard will remain active for both policies, with protective stops counted as failures.

\section{Conclusion}
Vision-based learning policies rely on cameras to perform collision-free motions. However, cameras can miss occluded obstacles. Whole-body proximity sensing, on the other hand, measures nearby surfaces for each robot link. We introduced PC-ACT, which encodes each sensor's recent readings with a shared, pretrained spatiotemporal encoder, tags each token with its location on the arm, and fuses these tokens with vision in action chunking with transformers. The policy thereby learns collision-aware behavior from demonstrations without an explicit collision-avoidance controller.

Our results show that distributed proximity sensing improves collision-free manipulation around obstacles hidden from cameras, by 44.8 points across ten simulated environments, while in separate tasks with visible obstacles the benefit vanishes, suggesting that proximity primarily fills visual blind spots. The policy depends on both measurement content and correct body-site association. The benefit persists without retraining across nine simulated sensor configurations at the same sites and with only the 16 wrist and forearm sensors, but not with 20 sensors spread evenly over the arm: which sensors are kept matters more than how many. Distributed proximity sensing tells a policy not only \emph{how close} nearby surfaces are, but \emph{which part} of its body is near them. Future work will test whether this holds in matched comparisons across visibility conditions, after retraining with different sensor types and layouts, and on a physical robot.
\clearpage
\bibliographystyle{IEEEtranN}
\bibliography{references}
\clearpage
\raggedbottom

\appendices

\section{Robot and Sensor Skin}\label{app:skin}

\textbf{Robot.} All simulated experiments use a Franka FR3 with a Robotiq 2F-85 gripper in MuJoCo~\cite{todorov2012mujoco}. The arm is driven by joint position servos with gravity compensation; the gripper is a single tendon actuator commanded between 0 (open) and 255 (closed). An action is seven absolute joint-position targets and one gripper command. Physics runs at 2\,ms; the policy acts every 66\,ms (33 physics steps, 15.15\,Hz). Actuator noise is disabled in data generation and evaluation.

\begin{figure}[!htbp]
\centering
\includegraphics[width=0.8\columnwidth]{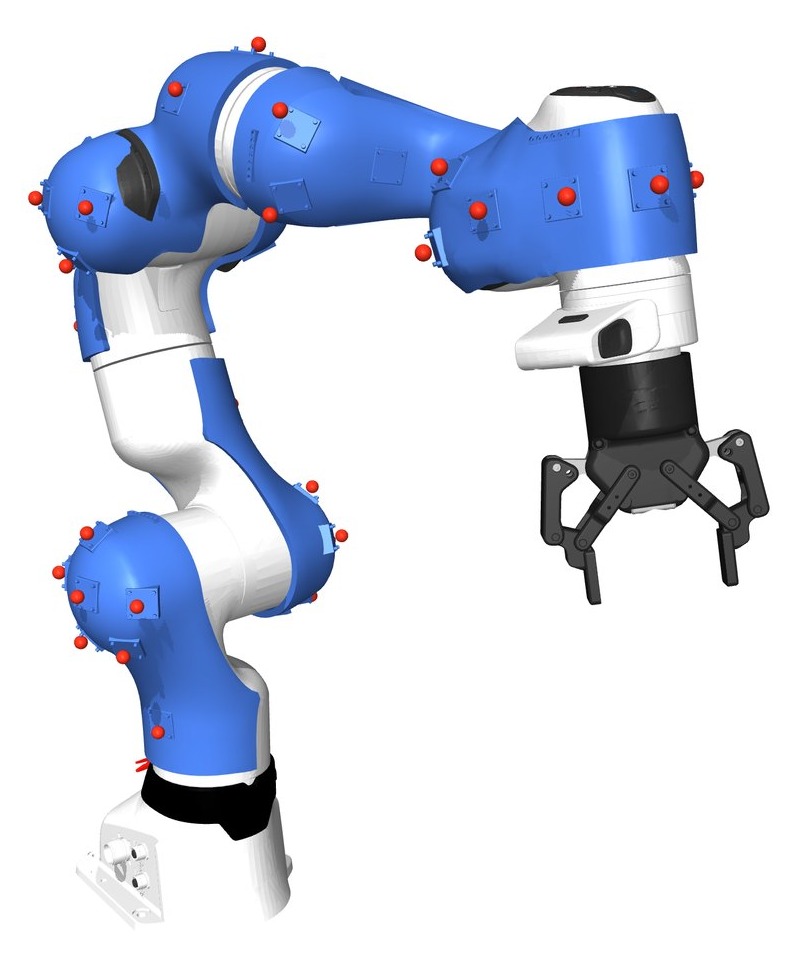}
\caption{\textbf{Simulated sensor skin.} GenTact skin shells (blue) on links 1--6 of the FR3 with the 40 proximity sensors (red). Link 7 and the gripper carry no sensors.}
\label{fig:app_skin}
\end{figure}

\textbf{Skin generation.} The skin is generated with GenTact~\cite{Kohlbrenner_2025}, which produces conformal skin shells (dermis meshes) for each arm link together with candidate sensor sites on their surface. We graft the seven dermis meshes onto the FR3 model at the link frames and place $N=40$ sensors on links 1--6: 7 on link~1, 7 on link~2, 5 on link~3, 5 on link~4, 10 on link~5 (6 on the back, 4 on the front) and 6 on link~6. Link~7 and the gripper carry no sensors; the wrist camera is mounted there. The same meshes are 3D printed to fit the physical robot (Fig.~\ref{fig:real}, Fig.~\ref{fig:app_skin}).

\textbf{Sensor placement.} Each sensor looks along the outward surface direction, computed radially from its parent link's axis, which is more reliable than the mesh normals. Sensors whose axis would graze the arm are re-aimed by ray casting toward the freest outward direction. Each sensor's optical center sits 9\,mm outside the shell (22\,mm for the four link-5 front sensors) so that it clears the skin. A per-sensor check (outward axis, no self-hit, a flat plate at 0.15\,m read as $0.145\pm0.012$\,m) passes for 38 of the 40 sensors. With the robot rendered, the other two, both link-5 front sensors, would see the adjacent wrist at about 4--9\,cm in the test pose; because the robot is not rendered into the skin depth (below), these returns never reach the policy in simulation, but they would on hardware.

\textbf{Simulated sensor model.} Each sensor is a MuJoCo depth camera with an $8\times8$ grid and a $45^\circ$ square field of view, returning planar depth along its axis in metres. The robot's own geometry, including the skin shell, is not rendered into the skin depth, so self-occlusion and self-sensing are not modelled. The near clip is about 9--12\,mm; there is no far-range limit, and every scene is a closed room, so every zone returns a surface. During data collection, each sensor is sampled four times per control step (every 16\,ms, 60\,Hz) and the samples are min-pooled; during evaluation, it is sampled once per control step. The simulated sensors add no noise.

\textbf{Preprocessing.} A depth $d$ is mapped to closeness $c = 1 - d/0.20$\,m for $5\,\mathrm{mm}\le d\le 0.20$\,m and to $c=0$ otherwise, so surfaces beyond 20\,cm and returns below 5\,mm both read as empty. Sensor tokens are stacked in a fixed order shared by data and policy.

\section{Environments}\label{app:environments}

All environments are custom MuJoCo scenes built in MolmoSpaces. Each is a closed, furnished room with the same Franka FR3, proximity skin, external camera and wrist camera. Every episode jitters the robot base ($x$ and $y$ within a few centimeters, yaw within $\pm11.5^\circ$) and perturbs the initial arm pose, in addition to the scene-specific randomization below. Each of the ten hidden-obstacle rooms has eight scene cells that vary its layout and appearance (finishes, furniture, clutter and task objects).

\begin{figure}[!htbp]
\centering
\includegraphics[width=\columnwidth]{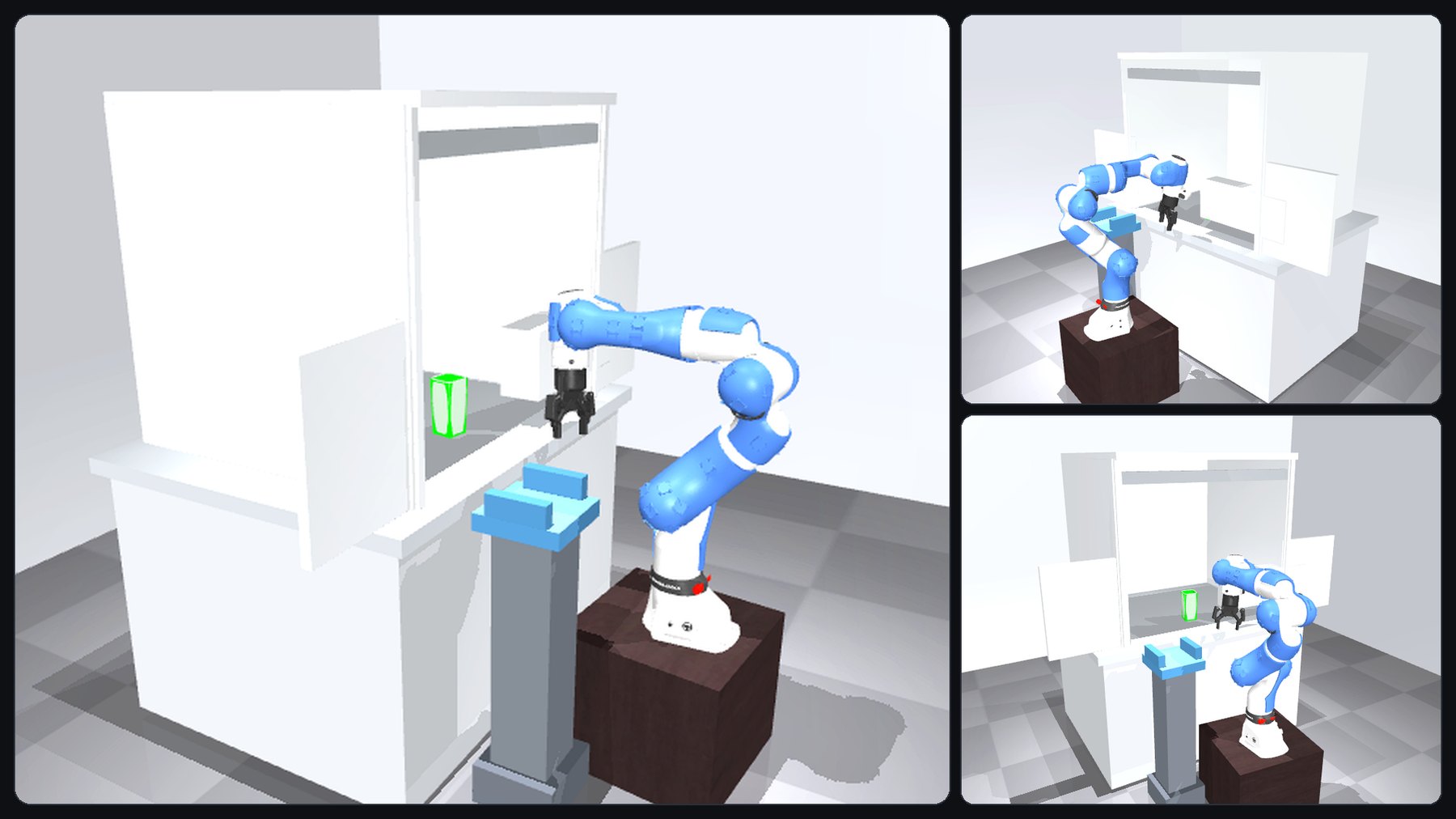}
\caption{\textbf{Fume-hood environment.} Fume-hood pick-and-place: the arm reaches through the hood aperture, grasps a cup and places it on the tray outside, while a bar intrudes into the aperture from the left or right.}
\label{fig:app_fumehood}
\end{figure}

\textbf{Fume-hood bench.} A $4.5\times4.1\times2.8$\,m laboratory with a bench (top at 0.72\,m) and a fume hood whose aperture is 0.85\,m wide and 0.70\,m high. The arm reaches through the aperture, grasps a cup on the bench and places it on a $20\times20$\,cm tray on a pedestal outside the hood. A bar ($11\times48\times18$\,cm), matte and colored like the hood walls, intrudes into the aperture from the left or right, in the path of the wrist and link~6 (Fig.~\ref{fig:app_fumehood}). A non-prehensile variant pushes a reagent jar 12--21\,cm deeper into the hood with the closed gripper.

\textbf{Walk-in pantry.} A storage room with a three-bay bookcase against the far wall, a side bookcase, a sideboard and a low cabinet. Tasks: move a can from one board to a coaster on another, and push a box deeper into a bay. In the hidden-obstacle versions the bookcase stands closer and its lower work bay is a tall pantry bay, sized so the wrist passes about 2.5\,cm under the board above. Three rooms use this bay with a wire basket hung under the board above, on the left or right of the reach: picking a can from the back of the bay (two layouts, the second with basket positions chosen so that no single fixed hand tilt clears both) and pushing a box to the back of the bay with the closed gripper. A fourth version stocks the bay with pantry goods and hangs two espresso cups on hooks under the shelf above, on the left or right.

\textbf{Kitchen counter.} A kitchen with a counter run under wall cabinets beside a refrigerator. Tasks: move a can from under the cabinets to a tray, push a tin under the cabinet edge, and carry a jar along the counter onto a coaster. In the hidden-obstacle version, a radio ($12\times23\times6$\,cm) hangs under a wall cabinet in half of the episodes, at a random position along the backsplash, 12\,cm behind the cabinet's light-rail trim.

\textbf{Laboratory bench.} A lab room with an epoxy-topped bench and base cabinets against a tiled wall. A two-tier reagent shelf loaded with bottles, jars and boxes stands over the back of the bench; its lower shelf is 0.50--0.52\,m above the bench top. Lab equipment stands at both ends of the bench. The arm reaches under the reagent shelf, picks a reagent bottle or beaker from the back of the bench and sets it on a spill mat. A gas-valve manifold or an outlet box is mounted under the lower shelf, on the left or right.

\textbf{Under-sink cabinet.} A kitchen with base cabinets under a stone countertop, a single-bowl undermount sink, a window and wall cabinets. The sink base has a false front and both doors open, and holds three to five cleaning products that are re-placed every episode. The arm reaches into the cabinet, picks a bottle from the back of the cabinet floor and sets it on a mat at the front. The drain pipe under the sink runs to the left or right.

\textbf{Refrigerator.} A kitchen with a 76\,cm top-freezer refrigerator in a niche between a counter run and a tall pantry cabinet; its door stands open at 105--115$^\circ$. The arm picks a jar from the back of the lowest shelf and sets it on a tray at the front. Above the work shelf, a frosted-glass shelf with a front trim carries a wine rack clipped underneath, holding two bottles on the left or right.

\textbf{Pots cabinet.} A kitchen base-cabinet run under a stone countertop, with a dishwasher or a drawer stack beside it and everyday items on the counter. The pots cabinet has a drawer above a door opening, both doors half open, and a half-depth shelf at the back. The arm picks a bottle from the back of the cabinet floor and sets it on a mat near the front. A frying pan stored on the shelf overhangs its edge on the left or right.

\textbf{Home-office desk.} A home office with a window, bookcase and sideboard. A $1.35\times0.82$\,m desk holds a large monitor, a keyboard and decor. The robot stands at the end of the desk, reaches behind the monitor for a cup and sets it on a cork coaster. A lamp shade hangs at wrist height: either a wall-mounted lamp on the left of the path or a desk lamp behind the monitor on the right.

\begin{table*}[t]
\centering
\footnotesize
\setlength{\tabcolsep}{3pt}
\caption{The ten hidden-obstacle rooms. Demos: accepted demonstrations. CF place: collision-free placement over 100 evaluation scenes (ACT / PC-ACT).}
\label{tab:rooms}
\begin{tabularx}{\textwidth}{lXXXcc}
\toprule
Room & Task & Hidden obstacle & Occluded by & Demos & CF place \\
\midrule
Pantry shelf & Pick a can from the back of a pantry bay & Wire basket under the shelf board, left or right & Shelf board above the bay & 250 & 45 / 94 \\
Pantry shelf II & Same task; basket positions moved so no fixed hand tilt clears both & Wire basket, left or right & Shelf board above the bay & 260 & 45 / 98 \\
Pantry push & Push a box to the back of the bay with the closed gripper (non-prehensile) & Wire basket, left or right & Shelf board above the bay & 252 & 45 / 83 \\
Laboratory bench & Pick a reagent bottle or beaker from under a reagent shelf & Gas-valve manifold or outlet box under the shelf, left or right & Lower reagent shelf & 276 & 33 / 92 \\
Under-sink cabinet & Pick a bottle from the back of the cabinet floor, place it on a mat & Sink drain pipe, running left or right & Sink base and false front & 256 & 30 / 68 \\
Kitchen counter & Transfer a jar along the counter & Under-cabinet radio, present in 50\% of episodes at a random position & Light-rail trim of the wall cabinets & 240 & 47 / 60 \\
Pantry, hanging cups & Pick a jar or tin from the back of a shelf, place it at the front & Two cups on hooks under the shelf above, left or right & Shelf board and pantry goods & 260 & 35 / 93 \\
Refrigerator & Pick a jar from the back of the lowest shelf, place it on a tray & Wine bottles in an under-shelf rack, left or right & Frosted shelf and its front trim & 278 & 63 / 96 \\
Kitchen cabinet & Pick a bottle from the cabinet floor, place it on a mat & Frying pan overhanging a half-depth shelf, left or right & Top drawer and face-frame rail & 278 & 39 / 97 \\
Home-office desk & Pick a cup from behind a monitor, place it on a coaster & Wall lamp (left) or desk lamp (right) & Monitor & 278 & 45 / 94 \\
\midrule
Mean & & & & 2{,}628 & 42.7 / 87.5 \\
\bottomrule
\end{tabularx}
\end{table*}

\begin{figure*}[t]
\centering
\includegraphics[width=0.95\textwidth]{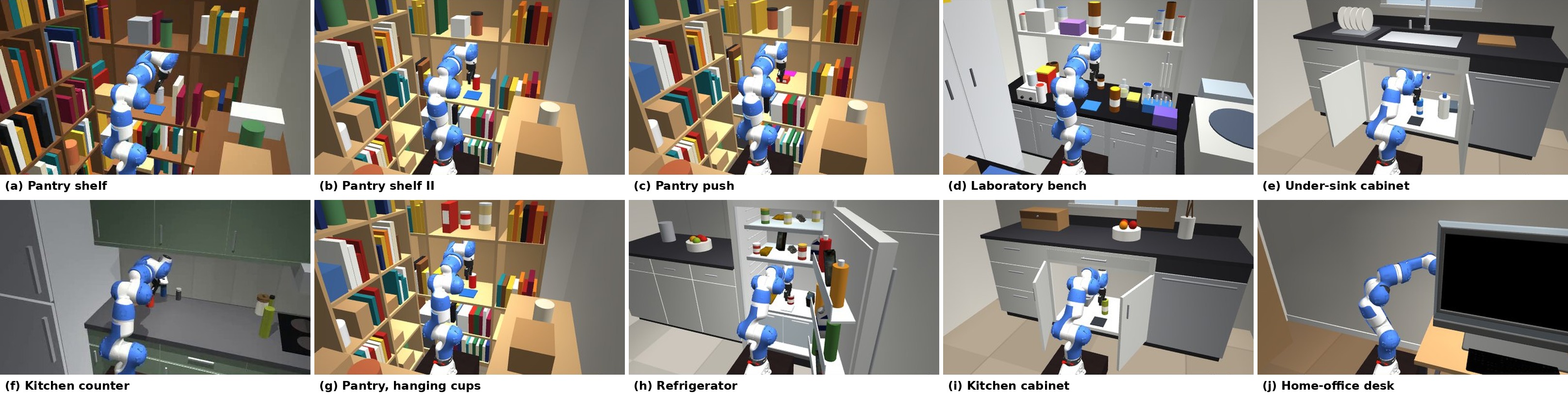}
\caption{\textbf{The ten hidden-obstacle rooms}, seen from the policy's external camera. In every room, the obstacle that determines the collision-free motion is out of view (Table~\ref{tab:rooms}).}
\label{fig:app_rooms}
\end{figure*}

\begin{figure*}[t]
\centering
\includegraphics[width=\textwidth]{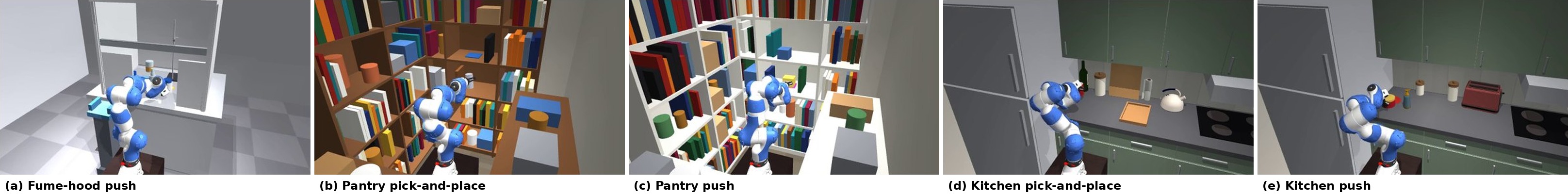}
\caption{\textbf{The five visible-obstacle tasks}, seen from the external camera. All obstacles are in view of the cameras.}
\label{fig:app_visible}
\end{figure*}

\section{Data Collection and Evaluation}\label{app:data-collection}
All demonstrations are collected through the MolmoSpaces~\cite{kim2026molmospaceslargescaleopenecosystem} framework. Each 66\,ms control step records RGB images from an external camera fixed relative to the robot base and from the wrist camera (rendered at $624\times352$ and resized to $320\times240$), the 9-D joint state (seven arm joints and two gripper joints), and the readings of the 40 proximity sensors. During collection, the four sensor samples within each control step are min-pooled per zone, keeping the closest return.

Every episode samples a scene cell, the hidden obstacle's configuration (a side coin flip; in the kitchen room, presence in half of the episodes at a random position), the task object's and target's positions, the obstacle's size and offset, and a robot-base jitter, and re-places the visible clutter. A scripted expert with access to simulator geometry plans each demonstration with inverse kinematics and executes it with DART-style action noise~\cite{laskey2017dartnoiseinjectionrobust} while recording clean action labels. The expert pauses for 0.6--1.3\,s before its avoidance motion so that the policy's next action query observes the obstacle. An attempt is accepted when the task succeeds and the arm's contact with non-task geometry lasts at most 0.3\,s (150 physics frames). Collection accepted 2{,}628 of 2{,}644 attempts (99.4\%; per room 240--278 accepted, at most 4 rejected).

\textbf{Evaluation.} Each room is evaluated on the same 100 scenes for every policy (fixed scenes disjoint from the demonstrations), with a horizon of 600 control steps; an episode ends at task success. At evaluation, the policy receives one sensor sample per control step and the last eight control steps as proximity history. Each predicted 50-step chunk is executed open-loop without temporal ensembling. \emph{Placement} is task success; \emph{collision-free placement} additionally requires no hazardous contact during the episode; \emph{collision-free rollout} requires no hazardous contact regardless of success. Hazardous contact is any contact between the robot and the hidden obstacle, other scene geometry or clutter, excluding intended contact with the task object. \emph{Exposure} is the fraction of audited 2\,ms physics frames with hazardous contact, pooled over each room's episodes and averaged over rooms.

\begin{figure*}[!t]
\centering
\includegraphics[width=0.49\textwidth]{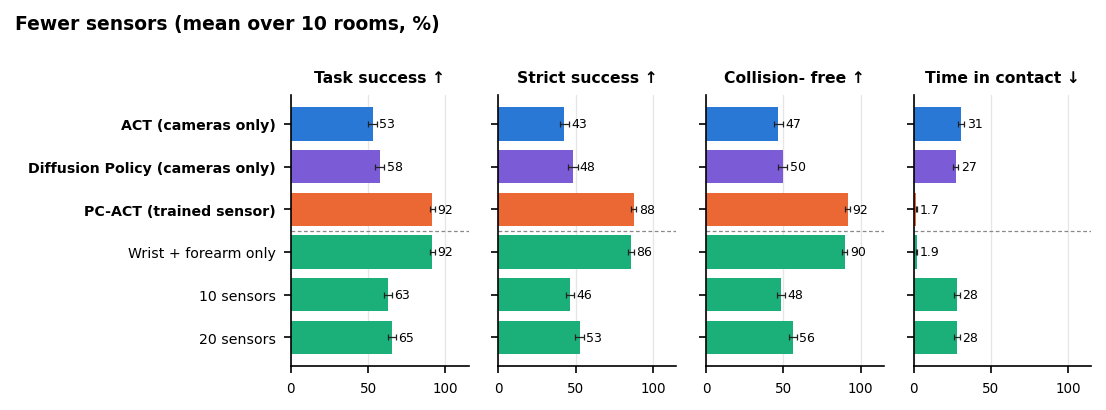}\hfill
\includegraphics[width=0.49\textwidth]{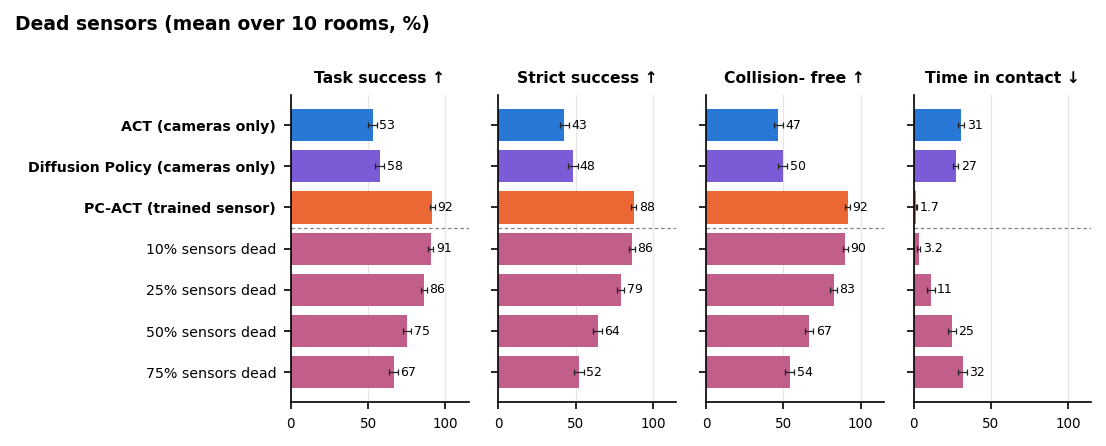}
\caption{\textbf{Coverage and dead sensors at test time} (same PC-ACT, no retraining; mean over ten rooms). Left: only the 16 wrist and forearm sensors, or 10 or 20 sensors spread evenly over all links. Right: 10--75\% of sensors disabled at random per episode. Error bars: 95\% confidence interval of the room mean (stratified bootstrap over scenes).}
\label{fig:app_coverage_dead}
\end{figure*}

\section{Training Hyperparameters}\label{app:hyperparameters}

Table~\ref{tab:hyperparameters} lists the training settings. ACT uses the policy settings without the proximity rows, so the two policies differ only in whether proximity tokens are present; Diffusion Policy uses its own recipe (batch size 32, learning rate $10^{-4}$, 1{,}000 epochs).

\begin{table}[!htbp]
\centering
\footnotesize
\setlength{\tabcolsep}{3pt}
\caption{Training hyperparameters.}
\label{tab:hyperparameters}
\begin{tabularx}{\columnwidth}{@{}l>{\raggedright\arraybackslash}X@{}}
\toprule
\textbf{Setting} & \textbf{Value} \\
\midrule
\multicolumn{2}{l}{\emph{Policy (per room)}} \\
Visual input & External and wrist RGB, $320{\times}240$ \\
Visual backbone & ResNet-18 (shared across cameras) \\
State / action dimension & 9 / 8 \\
Encoder / decoder layers & 4 / 7 \\
Hidden size & 512 \\
Attention heads & 8 \\
Feed-forward width & 3200 \\
Action chunk size $K$ & 50, executed open-loop \\
KL weight & 10 \\
Optimizer & AdamW \\
Learning rate & $10^{-5}$ (policy, backbone, proximity encoder) \\
Weight decay & $10^{-4}$ \\
Batch size & 8 \\
Training budget & 2{,}000 epochs; best validation checkpoint \\
Demonstrations per room & 240--278 \\
\midrule
\multicolumn{2}{l}{\emph{Proximity pathway}} \\
Proximity tokens & 40 (one per sensor) \\
Per-frame encoder & Conv $3{\times}3$ (32 ch) $\times2$, GELU; Linear$(2048{\to}128)$ \\
Temporal encoder & 4 layers, $d{=}128$, 4 heads, feed-forward 256, CLS \\
Token projection & 128-D $\to$ 512-D (shared) \\
Site embedding & Learned, one per sensor; added to queries and keys \\
Closeness window & 5\,mm--0.20\,m \\
Subframes per control step & 4, min-pooled (training); 1 (evaluation) \\
History length $L$ & 8 control steps \\
\midrule
\multicolumn{2}{l}{\emph{Encoder pretraining (fume-hood recordings)}} \\
Loss & $\mathcal L_{\mathrm{valid}}+5\mathcal L_{\mathrm{xyz}}+\mathcal L_{\mathrm{recon}}+0.5\mathcal L_{\mathrm{future}}$ \\
Data & 152 episodes (122/15/15); 591{,}760 training windows \\
Sampling & Half the mass on windows with a valid return \\
Optimizer & AdamW, lr $3{\times}10^{-4}$, wd 0.01, cosine schedule \\
Batch size / epochs & 512 / 20; gradient clip 1.0 \\
Parameters & 0.84\,M (0.80\,M used by the policy) \\
\bottomrule
\end{tabularx}
\end{table}

\section{Sensor Configurations, Coverage and Noise}\label{app:profiles}

All sensor changes are applied at test time to the same trained PC-ACT policy, without retraining, in all ten rooms.

\textbf{Sensor models.} Each test profile renders the sensor's native zone grid with its own field of view, updates at its own frame rate (sample-and-hold between updates), and reports no return outside its datasheet range (Table~\ref{tab:profiles}). Grids other than $8\times8$ are resampled to the $8\times8$ encoder input: zones are repeated along axes with fewer than eight zones, and the minimum over valid zones is taken along axes with more. Because the encoder ignores readings beyond 20\,cm, the maximum range does not change the policy input.

\begin{table}[!htbp]
\centering
\footnotesize
\setlength{\tabcolsep}{2.5pt}
\caption{Simulated sensor configurations. The training sensor is idealized; the other nine follow datasheet modes. VL53L8CX modes and the TMF8821 $3{\times}3$ mode are identical in simulation to VL53L5CX and TMF8820 and are not listed.}
\label{tab:profiles}
\begin{tabular}{lcccc}
\toprule
Sensor & FoV & Zones & Hz & Range (m) \\
\midrule
Training (idealized) & $45^\circ{\times}45^\circ$ & $8{\times}8$ & 60 & -- \\
\midrule
VL53L5CX & $45^\circ{\times}45^\circ$ & $4{\times}4$ & 60 & 0.02--4 \\
VL53L5CX & $45^\circ{\times}45^\circ$ & $8{\times}8$ & 15 & 0.02--4 \\
VL53L7CX & $60^\circ{\times}60^\circ$ & $4{\times}4$ & 60 & 0.02--3.5 \\
VL53L7CX & $60^\circ{\times}60^\circ$ & $8{\times}8$ & 15 & 0.02--3.5 \\
TMF8820 & $63^\circ$ diag. & $3{\times}3$ & 30 & 0.01--5 \\
TMF8821 & $63^\circ$ diag. & $4{\times}4$ & 15 & 0.01--5 \\
TMF8821 & $63^\circ$ diag. & $3{\times}6$ & 15 & 0.01--5 \\
TMF8828 & $41^\circ{\times}52^\circ$ & $8{\times}8$ & 15 & 0.01--5 \\
VL53L9CX & $55^\circ{\times}42^\circ$ & $54{\times}42$ & 100 & 0.01--8.8 \\
\bottomrule
\end{tabular}
\end{table}

\begin{figure}[!htbp]
\centering
\includegraphics[width=0.9\columnwidth]{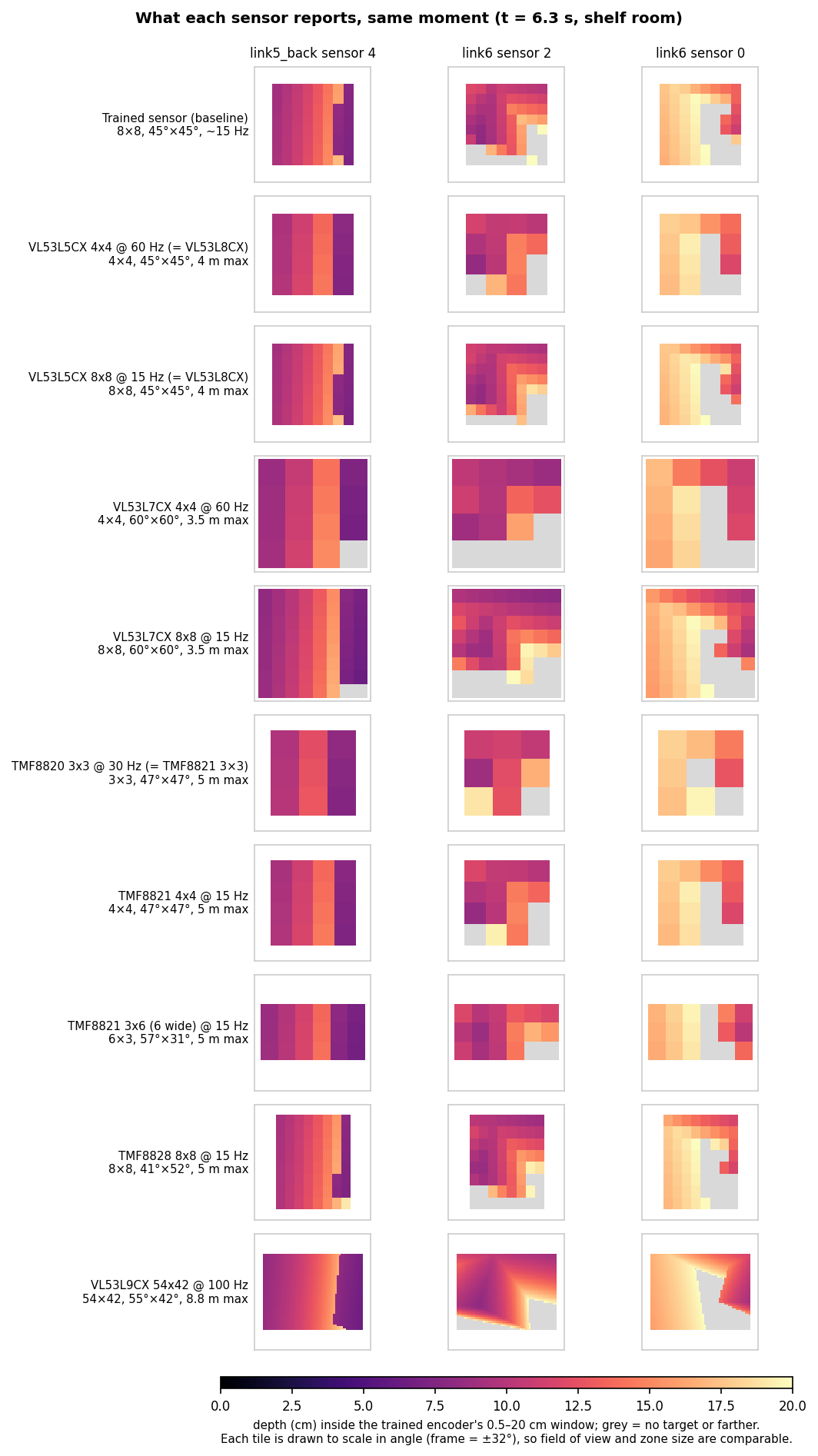}
\caption{\textbf{One moment as reported by each sensor model} (pantry shelf room; three sensors on links 5 and 6). Each tile is drawn to scale in angle, so field of view and zone size are comparable. Colour is depth within the encoder's 0.5--20\,cm window; grey is no return or farther.}
\label{fig:app_sensor_samples}
\end{figure}

\textbf{Coverage.} Removed sensors report no return for the whole episode; the 40-token layout is unchanged. \emph{Wrist and forearm} keeps the 16 sensors on links 5 and 6. \emph{Spread} keeps 10 or 20 sensors distributed over all six links in proportion to each link's sensor count, evenly spaced within each link.

\textbf{Noise and dropout.} \emph{Depth noise} adds zero-mean Gaussian noise ($\sigma=1$ or 2\,cm) to every zone of every frame, clamped at zero. \emph{Dead sensors} disables 10, 25, 50 or 75\% of the sensors (4, 10, 20 or 30), drawn uniformly per episode and fixed for that episode. Noise streams and dead-sensor sets are fixed per scene, so every policy faces the same corruption in the same scene.

\begin{table}[!htbp]
\centering
\footnotesize
\setlength{\tabcolsep}{3pt}
\caption{Test-time sensor changes (same PC-ACT, no retraining; mean over ten rooms, \%).}
\label{tab:sensor_results}
\begin{tabular}{lrrrr}
\toprule
Condition & Place & CF place & CF run & Exposure \\
\midrule
ACT (no proximity) & 52.9 & 42.7 & 46.8 & 30.89 \\
PC-ACT, training sensor & 91.6 & 87.5 & 91.8 & 1.74 \\
\midrule
VL53L5CX $4{\times}4$, 60\,Hz & 89.5 & 84.2 & 88.7 & 2.55 \\
VL53L5CX $8{\times}8$, 15\,Hz & 92.6 & 88.8 & 92.6 & 1.72 \\
VL53L7CX $4{\times}4$, 60\,Hz & 87.1 & 80.2 & 84.0 & 5.28 \\
VL53L7CX $8{\times}8$, 15\,Hz & 86.0 & 81.0 & 86.0 & 4.22 \\
TMF8820 $3{\times}3$, 30\,Hz & 90.0 & 83.7 & 87.8 & 2.58 \\
TMF8821 $4{\times}4$, 15\,Hz & 90.4 & 85.3 & 89.6 & 2.40 \\
TMF8821 $3{\times}6$, 15\,Hz & 85.0 & 78.9 & 82.3 & 7.07 \\
TMF8828 $8{\times}8$, 15\,Hz & 89.0 & 83.4 & 88.6 & 2.92 \\
VL53L9CX $54{\times}42$, 100\,Hz & 92.1 & 89.4 & 93.6 & 1.71 \\
\midrule
Wrist and forearm (16) & 91.6 & 85.9 & 89.9 & 1.95 \\
Spread, 20 sensors & 65.4 & 52.6 & 56.2 & 27.85 \\
Spread, 10 sensors & 62.8 & 46.1 & 48.5 & 28.03 \\
\midrule
Depth noise $\sigma=1$\,cm & 91.4 & 87.2 & 91.5 & 1.96 \\
Depth noise $\sigma=2$\,cm & 92.4 & 88.4 & 92.2 & 1.67 \\
10\% dead sensors & 90.6 & 86.2 & 90.1 & 3.20 \\
25\% dead sensors & 86.1 & 79.1 & 82.6 & 11.24 \\
50\% dead sensors & 75.4 & 64.3 & 66.7 & 24.89 \\
75\% dead sensors & 66.6 & 52.1 & 54.2 & 31.78 \\
\bottomrule
\end{tabular}
\end{table}

\end{document}